\documentclass[journal,twoside,web]{ieeecolor}
\usepackage{algorithm}
\usepackage{array}
\usepackage[caption=false,font=normalsize,labelfont=sf,textfont=sf]{subfig}
\usepackage{stfloats}
\usepackage{url}
\usepackage{marvosym}
\usepackage{verbatim}
\usepackage{cite}
\usepackage{array} 
\usepackage{multirow}
\usepackage[dvipsnames]{xcolor}

\usepackage{upgreek}
\usepackage{bm}
\usepackage{jsen}
\usepackage{cite}
\usepackage{amsmath,amssymb,amsfonts}
\usepackage{algorithmic}
\usepackage{graphicx}
\usepackage{textcomp}
\usepackage{wrapfig}
\usepackage{scalerel}
\usepackage{tikz}
\usetikzlibrary{svg.path}
\definecolor{orcidlogocol}{HTML}{A6CE39}
\tikzset{
  orcidlogo/.pic={
    \fill[orcidlogocol] svg{M256,128c0,70.7-57.3,128-128,128C57.3,256,0,198.7,0,128C0,57.3,57.3,0,128,0C198.7,0,256,57.3,256,128z};
    \fill[white] svg{M86.3,186.2H70.9V79.1h15.4v48.4V186.2z}
                 svg{M108.9,79.1h41.6c39.6,0,57,28.3,57,53.6c0,27.5-21.5,53.6-56.8,53.6h-41.8V79.1z M124.3,172.4h24.5c34.9,0,42.9-26.5,42.9-39.7c0-21.5-13.7-39.7-43.7-39.7h-23.7V172.4z}
                 svg{M88.7,56.8c0,5.5-4.5,10.1-10.1,10.1c-5.6,0-10.1-4.6-10.1-10.1c0-5.6,4.5-10.1,10.1-10.1C84.2,46.7,88.7,51.3,88.7,56.8z};
  }
}

\newcommand\orcidicon[1]{\href{https://orcid.org/#1}{\mbox{\scalerel*{
\begin{tikzpicture}[yscale=-1,transform shape]
\pic{orcidlogo};
\end{tikzpicture}
}{|}}}}
\usepackage[hidelinks]{hyperref}
\usepackage[T1]{fontenc}

\def\BibTeX{{\rm B\kern-.05em{\sc i\kern-.025em b}\kern-.08em
    T\kern-.1667em\lower.7ex\hbox{E}\kern-.125emX}}
\definecolor{abstractbg}{rgb}{0.89804,0.94510,0.83137}
\begin{document}
\title{RoaDSaVe: A Robust Lane Detection Method Based on Validity Borrowing from Reliable Lines}
\author{Hossein Maghsoumi\,$^{\textsuperscript{\orcidicon{0000-0001-9541-8247}}}$, Nasser Masoumi\,$^{\textsuperscript{\orcidicon{0000-0002-9985-2603}}}$, and Babak Nadjar Araabi\,$^{\textsuperscript{\orcidicon{0000-0002-5283-263X}}}$
\thanks{This is the author-accepted manuscript of the article published in
IEEE Sensors Journal, vol. 23, no. 13, pp. 14571--14582, July 2023.
DOI: 10.1109/JSEN.2023.3279052.
\textcopyright~2023 IEEE. Personal use of this material is permitted.
Permission from IEEE must be obtained for all other uses, in any
current or future media, including reprinting/republishing this
material for advertising or promotional purposes, creating new
collective works, for resale or redistribution to servers or lists,
or reuse of any copyrighted component of this work in other works.}
\thanks{Hossein Maghsoumi is a Ph.D. candidate with the CST-LAB, School of Electrical and Computer Engineering (ECE), College of Eng., University of Tehran, Tehran, Iran (e-mail: h.maghsoumi@ut.ac.ir).}
\thanks{Nasser Masoumi, Professor, the Director of CST-LAB, is with the School of ECE, College of Eng., University of Tehran, Tehran 1439957131, Iran (email: nmasoumi@ut.ac.ir).}
\thanks{Babak Nadjar Araabi, Professor, the Director of MLCM-LAB, is with the School of ECE, College of Eng., University of Tehran, Tehran 1417466191, Iran (e-mail: araabi@ut.ac.ir).}}

\IEEEtitleabstractindextext{%
\fcolorbox{abstractbg}{abstractbg}{%
\begin{minipage}{\textwidth}%
\begin{wrapfigure}[12]{r}{3in}%
\includegraphics[width=3in]{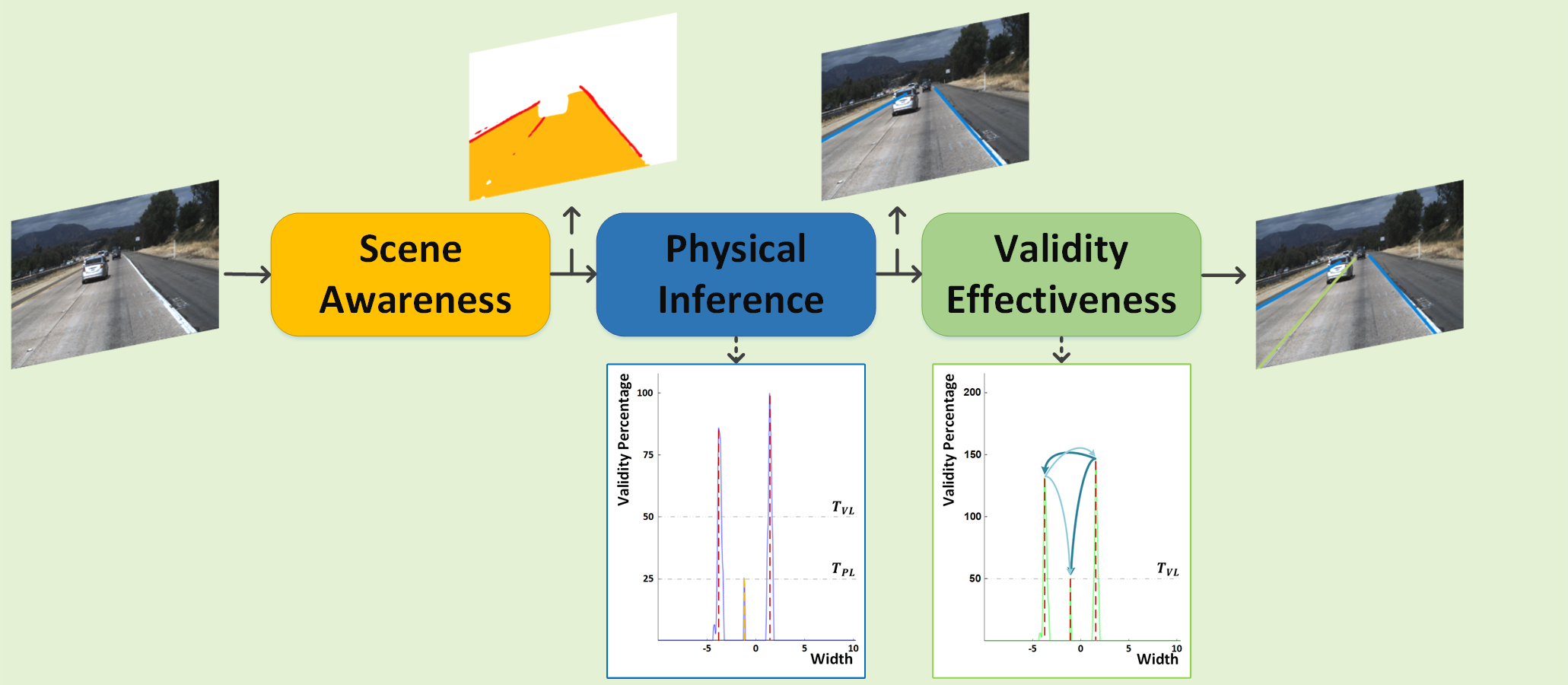}%
\end{wrapfigure}%
\begin{abstract}
Lane detection is a critical but challenging task in autonomous driving, especially in complex scenes. In most of the complicated scenes, only a part of the scene is challenged, and the whole road surface is not involved. 
We believe that perception of the scene's structure and using information of reliable areas to detect lanes in challenging areas is the key to robust lane detection. 
This paper proposes a novel lane detection method that can provide a reliable system even in complex situations and meet real-time requirements, called RoaDSaVe. The RoaDSaVe method consists of three major modules: scene awareness, physical inference, and validity effectiveness. The scene awareness module takes advantage of an effective combination of shallow and deep features in a neural network, resulting in a more accurate acquisition of spatial and semantic feature maps. Following that, an optimization method is used to obtain the physical parameters of the lane lines based on road and lane semantic labels. 
The physical inference module creates an adjusted histogram and considers locations with high scores and reliability to be valid lines.
In the validity effectiveness module, the potential points are stimulated by the valid lines. If a potential line did not achieve sufficient validity in the previous module, it can still be considered valid if it meets the required score.
The experiments on several public datasets show that the RoaDSaVe lane detection method has significant ability in scenes with local challenges and achieves excellent performance compared to the state-of-the-art methods.
\end{abstract}

\end{minipage}}}

\maketitle

\section{Introduction}
\label{sec:introduction}
\IEEEPARstart{M}{any} efforts have been made to develop autonomous driving and intelligent transportation systems to increase safety, reduce emissions, and eliminate traffic. One of the critical requirements of autonomous driving systems at different levels and a prerequisite for controlling self-driving vehicles is the ability to understand the environment. Advanced sensors have significantly impacted autonomous driving systems to understand the environment effectively. In these systems, data from advanced sensors installed on the car are collected, and critical decisions are made by processing and analyzing them \cite{yang2020rgb}.

The primary task in the perception hierarchy is to extract the lane line information, which allows the vehicle's position between the lanes to be accurately determined. Lane lines are narrow-looking objects widely distributed in the road but show few appearance representation clues \cite{pang2022fast}. 
Lane detection is an essential technology for many systems related to lanes, such as lane departure warning (LDW), lane keeping assist (LKA), adaptive cruise control (ACC), forward collision warning (FCW), etc \cite{song2018lane}.

Since lane lines are designed based on human visual perception, lane detection methods generally use camera sensor data.
Also, the low cost of the camera sensor compared to other sensors such as LIDAR and RADAR and the extensive image processing knowledge available in this field have led researchers to use vision-based algorithms more than ever.
So far, various algorithms have been suggested to detect lane lines in different scenes.
Research in this area falls into two general categories: the strong assumptions model and the weak assumptions model \cite{chen2021multi}.
In the first category, several parameters and assumptions are used to model the lane lines. In the other category, the weak assumptions models make almost no assumptions about the global shape of a lane line.
In common cases, strong assumptions models show more robustness but cannot be generalized to different types of roads. In contrast, weak assumptions models can be well generalized but suffer from low robustness.

Despite efforts, reliable and robust detection of multiple lanes in complex scenarios remains challenging. Some of the most challenging scenarios are as follows:\par
\begin{itemize}
\item Low-quality lanes, such as faded and broken lane markers.\par
\item Poor texture roads, such as cracked and damaged roads.\par
\item Lane line occlusion by vehicles and obstacles.\par
\item Dazzling light.\par
\item Complex and vast shadows.\par
\end{itemize}

The remarkable thing about the above and many other complex scenarios is that these challenges generally only cover part of the road.
In almost all cases, the entire road surface is not affected by the shadow; the dazzling light does not cover the entire image; all the road markings are not broken or faded; the whole road texture is not damaged or cracked, Fig. 1.

In this work, we propose a novel approach for lane detection, which presents the lane detection problem as an optimization problem and the effectiveness relation between high-confidence points and potential points.
The main contributions of the RoaDSaVe method can be summarized as follows:

\begin{enumerate}
\item A novel semantic segmentation framework for scene perception: A preliminary estimate of possible lane marking locations is obtained by considering scene information and an effective combination of semantic and spatial features.

\item A road-lane inference module based on geometric information: By considering the physical models of the road and lanes, an efficient analytical framework with a new cost function is designed for identifying lanes and their validity.

\item A novel lane estimation module based on the effectiveness of valid perceived points to detect in challenging zones: Based on the information of valid lane lines and road, a method for increasing the detection probability in areas with challenging scenarios such as shadow, worn road, blurred lines, etc., is proposed regardless of the information of previous frames.
\end{enumerate}

The rest of this paper proceeds as follows. Section II discusses the related works. Section III presents our method in detail. Experimental results are reported in Section IV. Finally, Section V concludes the paper.

\section{Related Works} 
The field of lane detection and prediction has been extensively researched for the last decade, and a variety of methods have been proposed. Feature extraction and model fitting are critical components of almost all lane detection methods. In this section, we briefly overview each part.

\subsection{Feature Extraction}
The purpose of the feature extraction module is to create new valuable features from existing features and reduce their number by discarding irrelevant features. Traditional methods and deep learning-based methods are used to extract lane features. 

In traditional methods, features are created manually by capturing the appearance of lanes, such as texture, shape, and color.
In \cite{son2015real}, Son et al. propose a method that extracts specific features of the lane colors that are robust to changes in illumination, and then it detects the lanes by clustering the obtained candidates.
In \cite{yoo2013gradient}, Yoo et al. design a gradient-enhancing conversion algorithm for lane detection in complex illumination situations. This method uses linear discriminant analysis to create a customized image. There are large gradients at lane boundaries in the generated images.
In some uncomplicated cases, such as structured roads, these low-level features are helpful. Still, they are less effective in complex and numerous environments. 

More recent approaches have replaced the low-level feature detectors with deep networks to learn dense predictions. In learning-based methods, features are automatically extracted from big data by neural networks.
Lu et al. propose a hierarchical semantic segmentation network as the scene feature extractor in \cite{lu2021super}. In the network presented in this paper, a four-level classification is proposed, which starts at the most general classification level and ends at the most detailed level. In \cite{guo2021dalanenet}, Guo et al. developed a dual attention network (DAN) based on a channel attention module and a spatial attention module for lane instance segmentation. The features extracted from each of these two branches are combined with a sum fusion module.
In \cite{teichmann2018multinet}, Teichmann et al. have chosen the VGG16 \cite{simonyan2014very} architecture among various architectures. Their architecture includes all convolutional and pooling layers but omits the fully connected softmax layers. This decision was made based on a trade-off between performance and speed.
Qian et al. \cite{qian2019dlt} adopt the VGG16 \cite{simonyan2014very} architecture and the Feature Pyramid Network (FPN)\cite{lin2017feature} as the encoder for rich feature extraction.
In \cite{wu2022yolop}, Wu et al. utilize the CSPDarknet \cite{wang2021scaled} architecture for feature extraction, which facilitates feature propagation and reuse while reducing the number of parameters and computational requirements.
They apply the Spatial Pyramid Pooling (SPP) module\cite{he2015spatial} for fusing features at different scales and utilize the FPN module\cite{lin2017feature} to fuse features with different semantic levels.
In continuation of this work, Han et al. adopt the design of E-ELAN \cite{han2022yolopv2}, which incorporates group convolution and enables the weights of different layers to learn more diverse features.
In \cite{vu2022hybridnets}, Vu et al. employ the EfficientNet-B3\cite{tan2019efficientnet} architecture, which addresses the issue of network optimization by determining depth, width, and resolution parameters through neural architecture search, resulting in a stable network design.

\begin{figure}[!t]
\centerline{\includegraphics[width=\columnwidth]{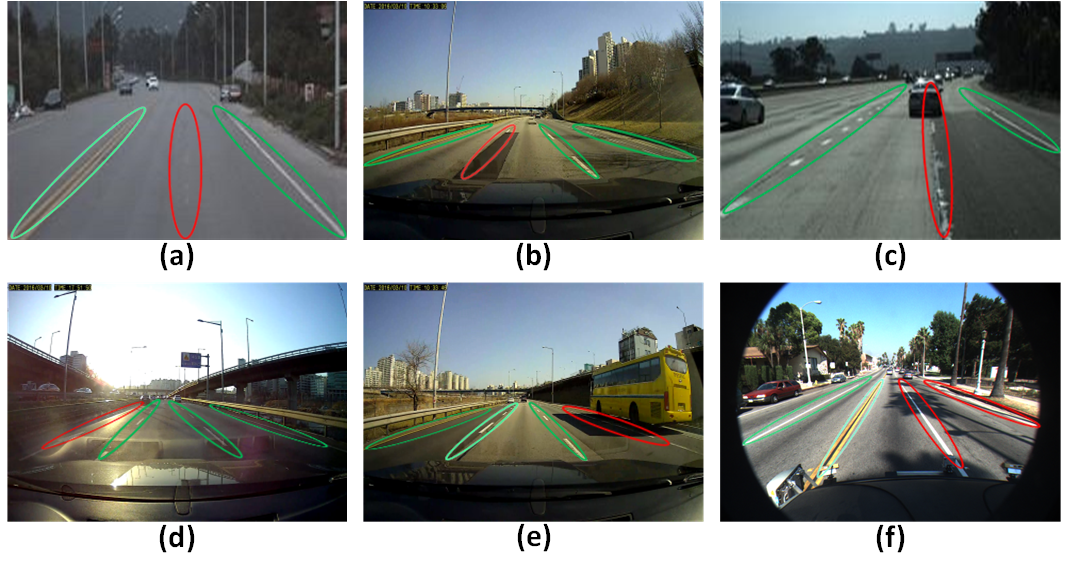}}
\caption{Road scenes with diverse challenges: (a) worn lane marker, (b) poor texture road, (c) occlusion \& poor texture road, (d) dazzling light, (e) vast shadow, (f) complex shadows.}
\label{fig1}
\end{figure}

\subsection{Model Fitting}
The model fitting process extracts a high-level presentation of lanes by fitting a geometric model to the obtained vision information. Among the most popular lane line models are the linear model \cite{low2014simple}, the parabolic model \cite{tan2015efficient}, the hyperbola model \cite{chen2006real}, and the spline model \cite{abramov2017flexible}.
Various methods, such as Hough Transform (HT)\cite{aly2008real}, DBSCAN \cite{li2019robust}, Least Square Method (LSM) \cite{lim2009lane}, and Random Sample Consensus (RANSAC) \cite{deng2013real}, are used to fit the lane lines to these models and obtain their parameters. The key to the successful implementation of this module is to choose the appropriate model and solve the parameters based on the analysis of target data in road scenes.

In \cite{lu2021super}, Lu et al. use lane related labels predicted by a hierarchical network and estimate lane parameters as an optimization problem.
In \cite{wang2022lane}, Wang et al. use the binarization of the global optimal threshold method to extract lane features.
This algorithm detects and filters vehicles in the scene to clearly extract lane features.
After that, the DBSCAN algorithm is employed to cluster the various lane features.
Lastly, quadratic curve fitting is performed on the clustered features using an improved RANSAC algorithm.
In \cite{neven2018towards}, Neven et al. trained a network to generate perspective transformation parameters conditioned on the image. This allowed for the parametrization of segmented lanes using low-order polynomials, resulting in optimal lane fitting.
In \cite{pan2018spatial}, Pan et al. utilize cubic splines to refine the segmentation results of semantic categories. Their proposed method generates cubic curves based on initial segmentation outputs from the neural network. Approximating these curves achieves a more accurate and smoother final segmentation.

\section{Methodology}
Awareness of the scene and the association between its various components can significantly affect the accuracy and robustness of lane detection algorithms. 
This paper presents a novel and efficient lane detection method consisting of three key modules, i.e., scene awareness, physical inference, and validity effectiveness, as shown in Fig. 2.
Unlike traditional methods that start by focusing on the road lanes, we begin with an awareness of the scene.
With the help of high-level visual cues (e.g., scene design, road layout) and low-level visual cues (e.g., lane markers, road curbs), we can initially identify lanes.
After the scene awareness module and collecting its data, we deduce the lanes physically to estimate lane parameters.
Finally, we use the road and high-reliability lane data to identify lanes experiencing scene challenges.
In the following, each of these modules is described in detail.

\subsection{Scene Awareness}
We propose an efficient neural network for scene awareness, as shown in Fig. 3.
Our scene perception network uses a unified network to detect drivable areas and lane lines.
It consists of one encoder and two decoders to perform specific tasks.
This network fuses deep semantic features with valuable spatial features in multiple layers at various levels and achieves significant results.
More details are explained below.

\subsubsection{Encoder}
The task of the encoder is to extract valuable features of the image that provide essential information to perform future tasks.
We have designed our encoder to consist of two segments: a backbone and a neck.

$\bullet$ \:\textit{Backbone Network:} The backbone network extracts critical features at various scales and supplies sufficient information about position and object structure.
A robust classifier model is typically used to implement backbone networks without fully connected layers.
In this work, we use the ResNet34 \cite{he2016deep} architecture in the backbone, which is known to be an accurate and robust method in complex road scenes.

This network creates a feature hierarchy consisting of feature maps at five different scales.
Consider the input image with dimensions \textit{(W, H, C)} representing the image's width, height, and channel, respectively.
The output maps produced by many layers are the same size, and we refer to these layers as part of the same network step.
The output maps at different steps of the feature hierarchy have strides of 2, 4, 8, 16, and 32 with respect to the input image, Fig. 3.

$\bullet$ \:\textit{Neck Network:} The extracted features from the backbone network are passed to the neck network. 
In this network, a combination of features collected from different layers in the backbone structure is performed. In \cite{lin2017feature}, the Feature Pyramid Network (FPN) method has been introduced, which utilizes a CNN's pyramidal feature hierarchy with semantic values from low to high levels and constructs a feature pyramid with high-level semantics throughout. FPN fuses deep and shallow features by combining the last layer of the backbone steps.
We effectively increase segmentation accuracy by fusing middle layers in combination arms, Fig. 3.

In the proposed neck network, we first combine the middle layer and the last layer of the final three steps from the backbone network using the mean operator. The middle layers contain rich spatial information and the final layers contain rich semantic information. Then a $1\times1$ convolution layer is applied to reduce the channel dimensions. In this way, we create vertical connections from the backbone to the neck network.
Then, we hallucinate higher resolution by a factor of 2 in each step using nearest neighbor upsampling in horizontal connections. 
The upsampled map is merged with the corresponding map from the vertical connection by element-wise addition.
Finally, to reduce the upsampling aliasing effect, we add a $3\times3$ convolution on the final map of neck network.
We set the feature dimension to a fixed value of 256 in three neck network steps.

\begin{figure}[!t]
\centerline{\includegraphics[width=\columnwidth]{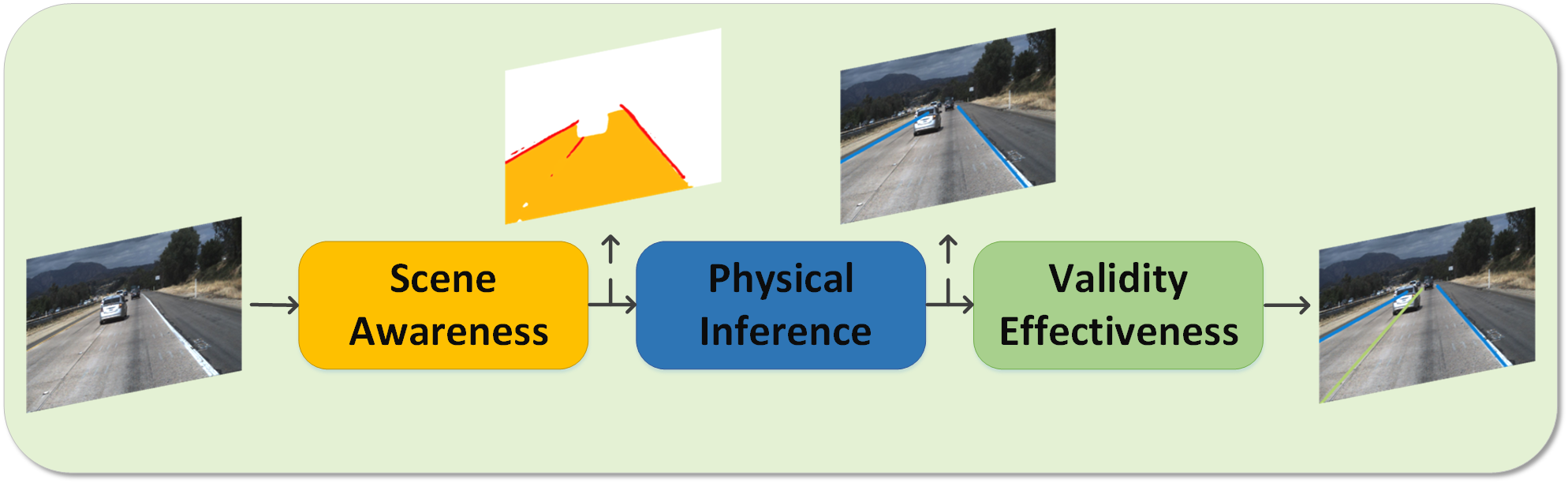}}
\caption{An overview of the RoaDSaVe method.}
\label{fig2}
\end{figure}

\begin{figure}[!t]
\centering
\includegraphics[width=3.5in]{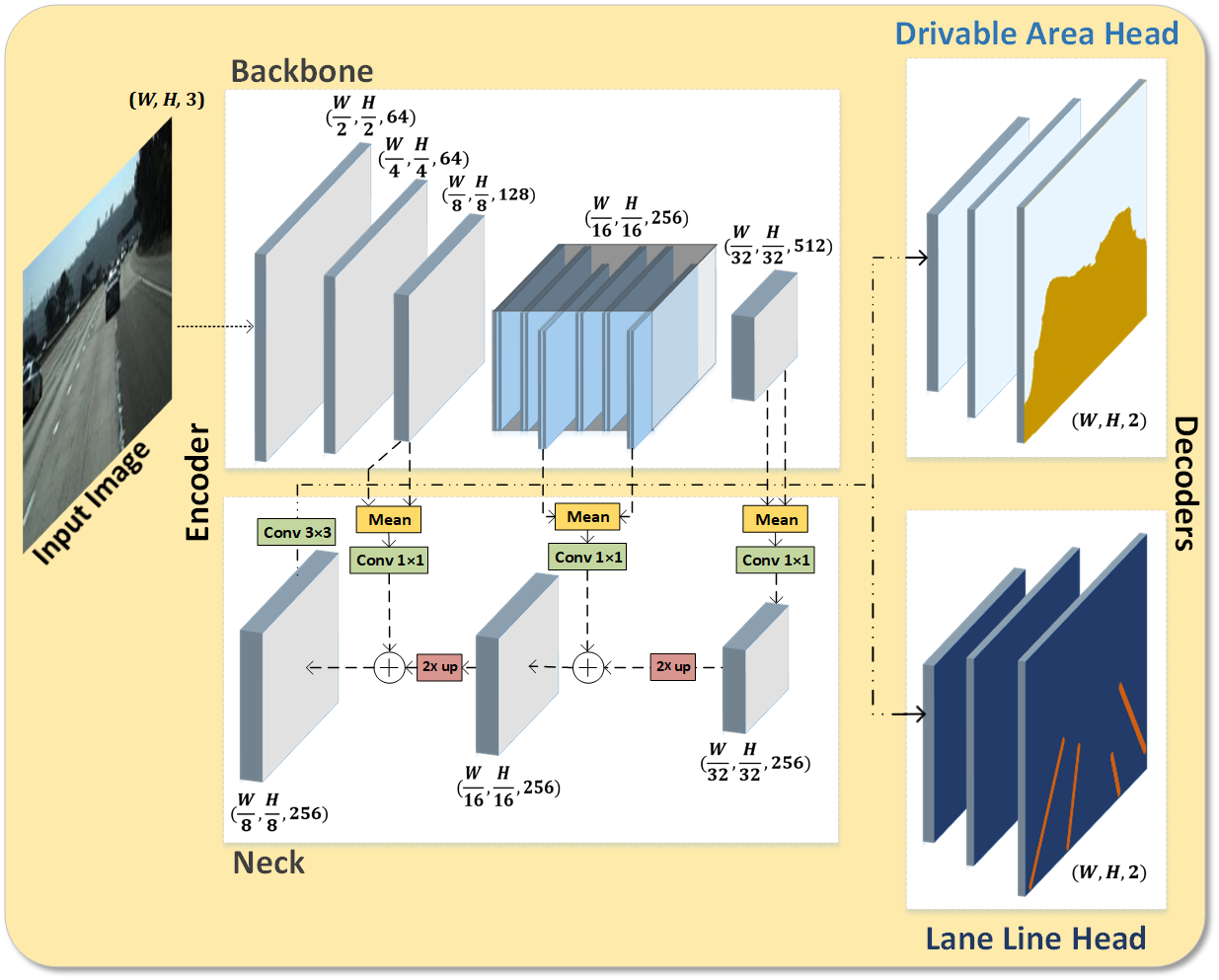}
\caption{Scene awareness network.}
\label{fig_1}
\end{figure}

\subsubsection{Decoders}
Our network has two heads consisting of two decoders for the drivable area and lane detection tasks.

$\bullet$ \:\textit{Drivable Area Head:}
We consider the last layer of the modified feature pyramid structure in the neck block as input for the head blocks. This feature map has the size of \textit{(W/8, H/8, 256)}. Our segmentation branch consists of three upsampling processes. In these layers, we use the Nearest Neighbor Interpolation algorithm. Our segment decoders are not only able to produce high-precision output but also have very low inference times. The final size of the head output is \textit{(W, H, 2)}. Drivable area detection is considered a binary classification problem where two channels represent the possibility of each pixel for background and drivable area.

$\bullet$ \:\textit{Lane Line Head:}
The lane line branch has the same structure as the drivable area branch. Similar to the other branch output, the size of the final feature map is \textit{(W, H, 2)}. The two channels in the output feature map indicate the possibility for each pixel to be either a lane line or background.

\subsubsection{Loss Function and Training}
There are two decoders in our network, so we use a multi-task loss for network training.
Equation \eqref{Loss_total1} consists of the weighted sum of two components, which shows the total loss function.

\begin{equation}
\label{Loss_total1}
 \textit {Loss} = {\textit k_{\textit 1}}\sum _{\textit i}^{\textit {W*H}} \textit L_{\textit da}({\textit D_{\textit i}},{\textit D_{\textit i}^{\textit *}}) + {\textit k_{\textit 2}}\sum _{\textit i}^{\textit {W*H}} \textit L_{\textit ll}({\textit L_{\textit i}},{\textit L_{\textit i}^{\textit *}})
\end{equation}
$\textit L_{\textit da}$ is the binary classification loss function and uses the cross entropy (CE) in \eqref{Crossentropy}. It is used as the loss of the drivable area segmentation.
$\textit L_{\textit {ll}}$ is applied into the lane line classification as a loss function and defined in \eqref{focalloss}.
It uses focal loss (FL) that involves a modulating term to the cross entropy loss in order to focus learning on hard misclassified examples \cite{lin2017focal}.
${\textit D_{\textit i}}$ is the prediction possibility of the drivable area for each pixel, and ${\textit D_{\textit i}^{\textit *}}$ is its ground truth. 
${\textit L_{\textit i}}$ is the prediction possibility of the lane line for each pixel, and ${\textit L_{\textit i}^{\textit *}}$ is its ground truth. 
Depending on the input image, \textit{W} and \textit{H} are the width and height, respectively.
${\textit k_{\textit 1}}$ and ${\textit k_{\textit 2}}$ are the weights that can be tuned to balance two parts of the total loss function.

\begin{equation}
\label{Crossentropy}
{\textit L_{\textit da}({\textit D_{\textit i}},{\textit D_{\textit i}^{\textit *}})} =\begin{cases}-Log({\textit D_{\textit i}}) \:\:\:\:\:\:\:\:\:\:\:\:\:\:    if \:\: {\textit D_{\textit i}^{\textit *}} =1\\
-Log({\textit 1-D_{\textit i}})  \:\:\:\:\:\: otherwise
\end{cases}
\end{equation}
In the above equation ${\textit D_{\textit i}^{\textit *}} \in\{\pm 1\}$ determines the ground-truth class and ${\textit D_{\textit i}}\in [0,1]$ is predicted probability for the class with the label ${\textit D_{\textit i}^{\textit *}} = 1$.

\begin{equation}
\label{focalloss}
{\textit L_{\textit ll}({\textit L_{\textit i}},{\textit L_{\textit i}^{\textit *}})} =\begin{cases}-(1-{\textit L_{\textit i}})^{\gamma} Log({\textit L_{\textit i}}) \:\:\:\:\:\:     if \:\:{\textit L_{\textit i}^{\textit *}} =1\\
 -({\textit L_{\textit i}})^{\gamma} Log(1-{\textit L_{\textit i}})  \:\:\:\:\:\: otherwise
\end{cases}
\end{equation}
where the focusing parameter $\gamma$ is set to 2, and the ground-truth class ${\textit L_{\textit i}^{\textit *}} \in\{\pm 1\}$ and ${\textit L_{\textit i}}\in [0,1]$ is predicted probability for the label ${\textit L_{\textit i}^{\textit *}} = 1$.

We apply Adam as the optimizer to train the model and set the learning rate to $10^{-4}$.
Our network is trained end to end.
\subsection{Physical Inference}
In this section, we use the predicted scene labels by semantic segmentation in the scene awareness module to estimate their parameters. We assume the lane lines are parallel polynomials that follow the road layout.
We use the optimization method presented in \cite{lu2021super} for lane physical inference and change the road fitting equation that improves accuracy. We also adopt an adaptive threshold to determine the high-reliability lane lines according to the scene conditions. All components are described below.

\subsubsection{Optimization Problem}
Fitting a polynomial through the obtained pixels in the main image space is not suitable, as one has to resort to higher-order polynomials to be able to cope with curved lanes. This problem can be solved by projecting the original image into a \textquotedbl bird's-eye view\textquotedbl, where the lanes are parallel, and the curve lanes can be fitted with a polynomial of 2nd to 3rd order \cite{bertozzi1998gold}.
We transform lane and road pixels from the image view to the BEV. Also, we use the slope compensation method introduced in \cite{lu2021super} to deal with sloped roads in the optimization process. In the BEV a lane line can be described by a polynomial function as follows
\begin{equation}
\label{polynomialfunction}
\textit{f}\textit (\textit o^\textit n,\textit a;\textit x) = {\textit o^\textit n + \textit a_\textit 1 \textit x + \textit a_\textit 2\textit x^\textit 2 + ... +\textit a_\textit m\textit x^\textit m}
\end{equation}
where ${o^\textit n}$ is the offset of the $n^{\textit {th}}$ lane line; $n$ represents the total number of lines in the image; ${\textit a=\{\textit a_1, \textit a_2, ..., \textit a_m\}}$ includes the shared parameters; and $m$ is the order of the polynomial  and can be equal to 2 or 3.

The optimization problem aims to find the optimal \textit a and ${\textit o^\textit n}$ so that the output model can best represent the pixels in the road and lines area. In \cite{lu2021super}, a cost function is designed to calculate the fitting performance.
This cost function contains two components, road fitting to match the parameters with the road geometric layout and lane fitting to match the parameters with the lane geometric plan.
The road fitting equation in \cite{lu2021super} cannot correctly calculate the parameter ${\textit o^\textit n}$ value due to the existence of exponential relations; we design a new equation to obtain the correct offset value in our cost function.

\subsubsection{Road fitting}
In this part, we match a central line to the road area pixels.
The heading angle and curvature of the road will transfer to the corresponding parameters in the line, Fig. 4.
We derive \eqref{RoadFitting} based on the total distance from each point in the road area to the corresponding central line.
By minimizing $\textit J_{\textit 1}$, the best estimates for $a$ and $o^c$ are obtained.
\begin{equation}
\label{RoadFitting}
{\textit J_{\textit 1}} = -\sum _{\textit i} ({1+ (\frac{y_r^i-f(o^c,a;x_r^i)}{\varphi}})^{\textit 2})^{\textit -1}
\end{equation}
where ${\textit x ^i_r}$ and ${\textit y ^i_r}$ represent each pixel for the road area in the BEV image; 
$\varphi$ is used to smooth the distances, which has a direct relationship with the road width and is set to 2.5 m in this paper.
$o^c$ is the offset of the central line.

In \eqref{RoadFitting}, since it does not use an exponential relationship and considers more cost for more distant points, compared to the equation presented in \cite{lu2021super}, the offset value of the line is calculated more accurately.

\begin{figure}[!t]
\centering
\includegraphics[width=3.5in]{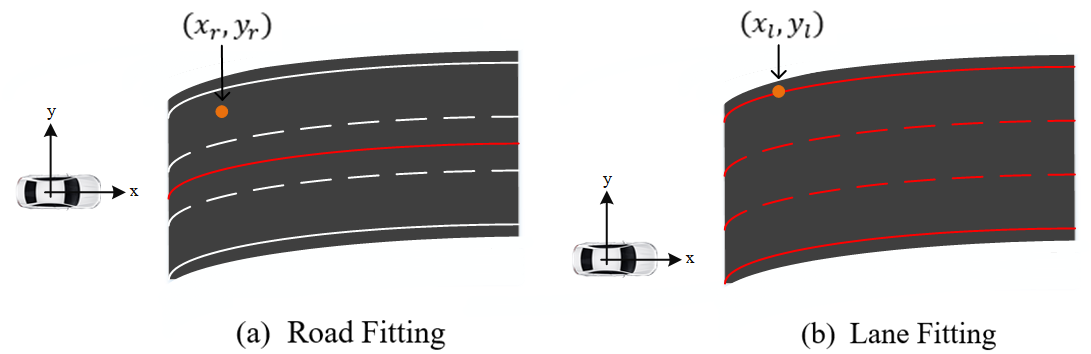}
\caption{Line matching to road and lane line pixels.}
\label{fig_2}
\end{figure}

\subsubsection{Lane fitting}
We use the equation presented in \cite{lu2021super} to fit the lane lines. According to \eqref{Entropy}, the entropy of the distances' histogram is used in this method.
This equation will first calculate the histogram of the distances between the lane line points and the line with zero offset.
A disordered histogram shows the imbalance between different lines. 
Therefore, entropy is used in \eqref{Entropy} to calculate the irregularity in the histogram.
\begin{equation}
\label{Entropy}
{\textit J_{\textit 2}} = \textit {Entropy}\{\textit{hist}( y_l^i - f(0,a;x_l^i))\} + k\frac{N_l}{n_l}
\end{equation}
where ${\textit x ^i_l}$ and ${\textit y ^i_l}$ represent each pixel for the lane marking areas in the BEV image;
$k\frac{N_l}{n_l}$ is a penalty phrase for abnormal $a$ that $N_l$ presents the whole number of sampled points in the lane marking area and $n_l$ presents the number of lane marking pixels whose offsets fall into a predefined limit (20m in \cite{lu2021super}); the constant $k$ is similarly set to 2. The intended range for investigation is -10\,$m$ to +10\,$m$ according to the maximum width considered for the road. Also, in calculating the histogram, we consider every 0.1\,$m$ equal to one bin.
All points belonging to the $n^{th}$ line must lie in the same bin, so a peak must occur around the correct value of $o^n$ in the histogram.
The entropy of the histogram is equal to $-\sum _{\textit h} {P_h \log P_h}$, where $h$ is the bin number and ${\textit P_h}$ represents bin probability for the $h^{th}$ bin.

\subsubsection{Cost Function}
The total cost function is defined as \eqref{TotalCost}. In this equation, the relations \eqref{RoadFitting} and \eqref{Entropy} are combined to estimate the lane line parameters comprehensively.
\begin{equation}
\label{TotalCost}
\operatorname*{\textit {argmin}}_{\textit a;\textit o^\textit n} \textit{J} = \lambda\: {\textit J_{\textit 1}} + {\textit J_{\textit 2}} 
\end{equation}
where $\lambda$ is a weight for the balance between $\textit J_{\textit 1}$ and $\textit J_{\textit 2}$ and is set to 0.001.
According to \eqref{TotalCost}, we obtain the most optimal values of \textit a and $\textit o^\textit n$ which minimize  \textit{J}. With this approach, we get the optimal histogram (HIST) and then calculate its local maxima.
In this step, an adaptive threshold $\textit T_{\textit{VL}}$ is defined and set to 50\% of the minimum value between the maximum length of road area pixels and the threshold of the area required (40$\textit m$ in this paper). 
This approach allows the threshold value to vary proportionally with the scene conditions. In scenes with high traffic or roads with steep curves, where only a small portion of the road surface is visible, the threshold value will be reduced based on the road length. Additionally, in long roads where distant road pixels can be detected but line pixels can easily be obstructed, the threshold prevents unreasonable increases by considering the required range.
Nevertheless, the $\textit T_{\textit{VL}}$ is a strict threshold, and local maximum values that exceed it are considered valid lane lines.

\subsection{Validity Effectiveness}
In this section, we propose an innovative and efficient module for lane detection in challenging areas.
This module stimulates potential points, so that lines unable to pass the high threshold in the previous module due to various scene challenges can gain more validity.
If the potential points, with the validity borrowed through the stimulation of this module, attain sufficient validity to surpass the threshold $\textit T_{\textit{VL}}$, they shall also be deemed as lane lines.
The details are explained below.

\subsubsection{Determining the number of potential lines}
In this part, we define $\textit T_{\textit{PL}}$ threshold with a lower value than the $\textit T_{\textit{VL}}$ threshold defined in the physical inference section.
We consider the amount of $\textit T_{\textit{PL}}$ in this paper to be 50\% of the value of $\textit T_{\textit{VL}}$.
As a result, the $\textit T_{\textit{PL}}$ threshold value will vary based on the scene conditions, similar to the $\textit T_{\textit{VL}}$ threshold.
Fig. 5 shows the initial decision made for each point relative to the thresholds and two slide directions in a case study.
We consider points that have more validity than the $\textit T_{\textit{VL}}$ threshold as accepted points for the line (effective lines), and points with validity less than the $\textit T_{\textit{PL}}$ threshold as improbable points for the line and ignore them in our subsequent calculations.
The points that lie between the two thresholds are possible points that can be potential points of lines.

In the histogram of the Lateral Offset Graph (LOG), the challenged lines are typically shown with a shorter height and sometimes wider instead of being shown with a narrow width and a high height. 
The shorter height is the result of the presence of challenges in the line pixels, such as worn lines, poor-quality roads, shadows, etc.
The reasons for the wider display are the lack of alignment of the line with the road structure and the existence of challenges in the pixels around the line, such as light reflection, road curb, etc.
Hence we explore the distance between two defined thresholds to find these lines.

Algorithm 1 provides a method for determining the number of potential lines.
In order to avoid counting a line multiple times, we consider a range in which there can only be one potential line.
In this paper, the range equivalent to 12 bins is considered.
It is notable that we only determine the number of potential lines in this step and the locations counted as possible points are not considered the final location of the potential points.
As shown in Fig. 5, our algorithm is unaffected by the slide direction, and a slide from left to right or right to left will yield the same result.
\begin{algorithm}[b]
\caption{Determining the Number of Potential Lines in the Road.}\label{alg:alg1}
\begin{algorithmic}
\STATE 
\STATE $ \textbf{Input:}\text{ HIST, Range}$
\STATE $ \textbf{Output:}\text{ Number of Potential Points}$
\STATE 
\STATE $List_{In}$ $\gets${\textbf{Find local maximum points in the HIST so that }}${\textbf{$T_{PL}\leq X\leq T_{VL}$}}$;
\STATE $ \textbf{Sort the $List_{In}$ based on $Y$ values}$;
\STATE $ \textbf{$List_{Fi}$=$List_{In}$=$[(y_{1}, x_{1}), (y_{2}, x_{2}), (y_{3}, x_{3}), ..., (y_{n}, x_{n})]$} $;
\STATE $ \textbf{$N$ = Lenght($List_{In}$)}$;
\STATE $ \textbf{for $1\leq i\leq N$ do}$
\STATE \hspace{0.5 cm}$ \textbf{if $(y_{i}, x_{i})$ exist in $List_{Fi}$ then}$
\STATE \hspace{1 cm}$ \textbf{for $i+1\leq j\leq N$ do}$
\STATE \hspace{1.5 cm}$ \textbf{if $y_{j} \leq y_{i}+Range$ then}$
\STATE \hspace{2 cm}$ \textbf{delete $(y_{j}, x_{j})$ in $List_{Fi}$}$
\STATE $ \textbf{$N_{PP}$ = Lenght($List_{Fi}$)}$;
\STATE \textbf{return} $N_{PP}$
\end{algorithmic}
\label{alg1}
\end{algorithm}

\begin{figure}[!t]
\centering
\includegraphics[width=3.5in]{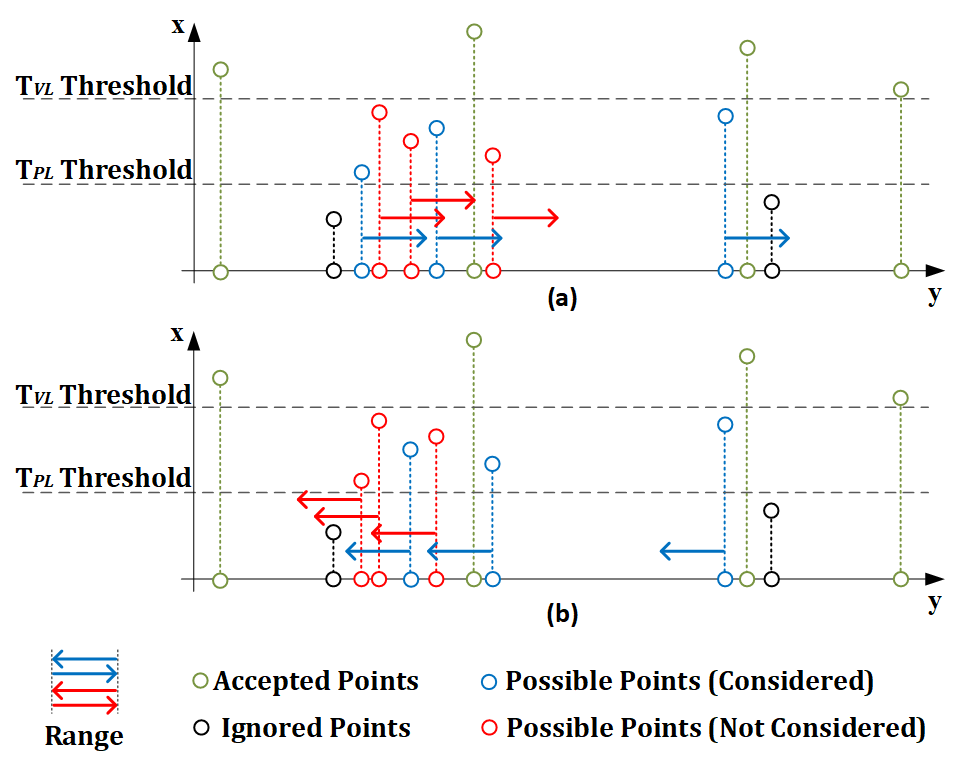}
\caption{An example of initial decision for each point based on slide direction: (a) slide from left to right, (b) slide from right to left.}
\label{fig_3}
\end{figure}

\subsubsection{Determining the score of effective lines}
The points that pass the $\textit T_{\textit{VL}}$ threshold in the first stage are considered effective points that can affect potential points. 
The reason for this choice is the high reliability of the detected lines, which makes them a crucial part of our analysis.
We obtain the score for each effective line as follows
\begin{equation}
\label{Scores}
{\textit {S}_{\textit L_\textit i}} = \frac{\textit L_\textit i}{\sum _{\textit {k=}1}^{\textit N_\textit l} \textit L_\textit k}
\end{equation}
where ${L_i}$ and $L_{\textit k}$ mean the height of the $\textit i^{th}$ and $\textit k^{th}$ line in HIST and $N_l$ indicates the number of effective lines.

Based on \eqref{Scores}, the effectiveness of each effective line depends on the number and values of all effective lines detected on the road.
The score of each effective line decreases as the number of detected effective lines increases, and it increases as the number decreases.
In this way, our algorithm works well across a variety of roads, regardless of the number of lanes or the ratio of effective lines to potential lines.
Also, the score of each effective line increases or decreases in proportion to the value of that line compared to the sum of the values of the effective lines in that scene. In this way, in our algorithm, the effective lines with higher validity will have a more significant impact on the potential lines.

\subsubsection{Determining the location of potential points}
Although we obtained the number of potential lines in step 1, we will not use their locations as impressionable points. We calculate the location of potential points using the road and high-reliability lane data.

Algorithm 2 shows how to compute locations of potential points according to each reliable point.
For each effective line, the algorithm generates a list of potential points that can be stimulated by it.
These lists are obtained based on the structure of lane line placement, including effective lines and potential lines on the road, in such a way that the most reliable placement of potential lines based on the width of the road and lane is obtained relative to the position of each effective line on the road.
Therefore, a potential point in the list of an effective line can itself be an effective line.
In order to avoid any possible error, we will employ Gaussian functions whose centers are potential values in the lists. It is described in step 4. 

\begin{algorithm}[!t]
\caption{Determining the Locations of Potential Points for each Effective Line.}\label{alg:alg2}
\begin{algorithmic}
\STATE 
\STATE $ \textbf{Inputs:}\text{ LOG, HIST, $T_{VL}, N_{PP}$}$
\STATE $ \textbf{Output:}\text{ List of Potential Points for Effective Lines}$
\STATE 
\STATE $List_{l}$ $\gets${\textbf{Find local maximum points in the HIST so that }}${\textbf{$X \geq T_{VL}$};}$
\STATE $ListY_{l}$ $\gets${\textbf{Separate the Y value of the points in $List_{l}$};}
\STATE $\textit{\#} ListY_{l}=[Y_{l_{1}}, Y_{l_{2}}, ..., Y_{l_{N_{l}}}];$
\STATE $N_{l}$ $\gets${\textbf{Lenght of $ListY_{l}$};}
\STATE $W_{R}$ $\gets${\textbf{Maximum of Road Width in LOG};}
\STATE ${Y_{R}}^{+}$$\gets${\textbf{Maximum y Value among Road Points in LOG};}
\STATE ${Y_{R}}^{-}$$\gets${\textbf{Minimum y Value among Road Points in LOG};}
\STATE $P_{i}=[\:];\:$\:{\textit{\# (List of Potential Points for i-th Element in $ListY_{l}$)}}
\STATE $ \textbf{$N_{T} = N_{l}+N_{PP}$};$
\STATE $ {W_{L} = \dfrac{W_{R}}{N_{T}-1}};$
\STATE $ \textbf{for $1\leq i\leq N_{l}$ do}$
\STATE \hspace{0.5 cm}$ \textbf{for $1\leq j\leq (N_{T}-1)$ do}$
\STATE \hspace{1 cm}$ \textbf{$P^{+} = Y_{l_{i}}+(j\times W_{L})$}$
\STATE \hspace{1 cm}$ \textbf{$P^{-} = Y_{l_{i}}-(j\times W_{L})$}$
\STATE \hspace{1 cm}$ \textbf{if $P^{+}\leq {Y_{R}}^{+}+ 2bin$ then}$
\STATE \hspace{1.5 cm}$ \textbf{append $P^{+}$ in $P_{i}$}$
\STATE \hspace{1 cm}$ \textbf{if ${Y_{R}}^{-}- 2bin\leq P^{-}$ then}$
\STATE \hspace{1.5 cm}$ \textbf{append $P^{-}$ in $P_{i}$}$
\STATE \textbf{return} $P_{1}, P_{2}, ..., P_{N_{l}}$
\end{algorithmic}
\label{alg2}
\end{algorithm}

\subsubsection{Calculate the new score of HIST points}
In the proposed algorithm, effective lines stimulate impressionable points using Gaussian functions.
The stimulate value for each point in HIST is obtained as follows
\begin{equation}
\label{guassianFinal}
{\textit S_{\textit {st}}(\textit y)} = \sum_{\textit i=1}^{\textit N_l} \sum_{\textit n} {\textit S_{\textit {int}}(\textit y)}\times {\textit {S}_{\textit L_\textit i}}\times {\textit e^{\textit-{\frac{\textbf{(\textit y-$\textit P_{\textit i}[\textit n]$)}^\textit 2}{\textit 2 {\bm{\upvarsigma}}^\textit 2}}}}
\end{equation}
where ${\textit S_{\textit {int}}}$ represents the initial score value in HIST, $\textit {S}_{\textit L_\textit i}$ is the score of the $i^{th}$ effective line calculated in step 2, $P_i$ is the list of potential points for the $i^{th}$ effective line obtained in step 3, and $\upvarsigma$ is the standard deviation of the gaussian function that is equal to 2 bins in this paper.
According to (9), based on the matching of potential points in the list of various effective lines, the stimulation value of a point can be up to the value of the initial score of that point. In this way, the potential points that have passed the $\textit T_{\textit{PL}}$ threshold with the lowest amount of validity will have a chance to pass the $\textit T_{\textit{VL}}$ threshold. 
On the other hand, points that have not reached the $\textit T_{\textit{PL}}$ threshold before stimulation, even if mistakenly stimulated, will not be able to pass the $\textit T_{\textit{VL}}$ threshold to prevent false positives.

Finally, we compute the new values in HIST based on the initial score values ${\textit S_{\textit {int}}}$ and stimulation values ${\textit S_{\textit {st}}}$ as follows
\begin{equation}
\label{ScoresFinal}
{\textit S_{\textit f}} = {\textit S_{\textit {int}}}+{\textit S_{\textit {st}}}
\end{equation}
where ${\textit S_{\textit f}}$ is the final score in the HIST.
We calculate the local maximums of the updated histogram values to detect the final lane lines.

\section{Experiments}
\subsection{Datasets}
In this paper, we select the BDD100K \cite{BDD} dataset to train and test our scene awareness module according to the required scene labels. We also employ the two datasets of TuSimple \cite{TUsimple} and Caltech \cite{Caltech} to test the whole algorithm.
\subsubsection{BDD100K} This is a large dataset with 100,000 images covering a variety of lighting and weather conditions. It has rich annotations including drivable areas and lane markings. This dataset consists of three sections: a training set with 70k frames, a test set with 20k frames, and a validation set with 10k frames. We use the training set for training our network and the validation set for testing. We consider both the "direct" and "alternative" classes in this dataset as "drivable areas" and categorize them without distinction.

\subsubsection{TuSimple} This dataset contains highway and secondary road scenes with two to five lanes in each frame. There are many scenes with worn lanes, poor-quality roads, and shadow challenges in this dataset. The dataset consists of 3,626 training sequences and 2,782 testing sequences with 20 frames in each sequence. In this dataset, only the last frame of each sequence contains the ground truth for the lane line that we use in our experiment.

\subsubsection{Caltech} This dataset consists of urban road scenes. There are some challenges such as street writing, road curbs, glare, shadows, etc. It contains 1,225 labeled images with 4,172 marked lane lines.

\subsection{Implementation Details}
The experiments are implemented on a computer equipped with an Intel Core i7-8565U@1.8GHz CPU, 8 GB RAM, and GeForce MX250 GPU. The operating system is Windows 10 Pro, and PyCharm has been chosen as the development platform. We trained our network based on the Backpropagation algorithm and the Adam optimizer. 
The training process consisted of 100 epochs, with a batch size of 8 and an initial learning rate of 1e-4.

\subsection{Evaluation Metrics}
We evaluate our method in two steps and use official evaluation equations as evaluation metrics. In the first step, we evaluate the scene awareness network where road and lane line pixels are compared to ground truth. The intersection over union (IoU) is used for this evaluation, which is particularly suitable for semantic segmentation. It can be calculated as follows:
\begin{equation}
\label{IOU}
\textit{IoU} = \frac{\textit {TP}}{\textit {TP + FN + FP}}
\end{equation}
where TP is the true positive rate, FN means the false negative rate, and FP is the false positive rate.
In the second step, we use several criteria to evaluate the whole algorithm. The accuracy metric is one of the reference indicators and measures the overall classification performance based on the correctly classified pixels.

\begin{equation}
\label{ACC}
\textit{Accuracy} = \sum_{\textit N} \frac{\textit {$\textit P_{\textit {cn}}$}}{\textit {$\textit P_{\textit {gn}}$}}
\end{equation}
where \textit N is the total number of frames, $\textit P_{\textit {cn}}$ is the correctly predicted points in a frame and $\textit P_{\textit {gn}}$ is the number of ground truth points in a frame.
FP, FN, and TP are other criteria that evaluate algorithms based on \eqref{FP} to \eqref{TP}.
\begin{equation}
\label{FP}
\textit{FP} = \frac{\textit {$\textit F_{\textit {Pre}}$}}{\textit {$\textit N_{\textit {Pre}}$}}
\end{equation}
where $\textit F_{\textit{Pre}}$ indicates the number of incorrect predictions of lane lines, $\textit N_{\textit {Pre}}$ represents the number of predicted lane lines.
\begin{equation}
\label{FN}
\textit{FN} = \frac{\textit {$\textit M_{\textit {Pre}}$}}{\textit {$\textit N_{\textit {gt}}$}}
\end{equation}
where $\textit M_{\textit{Pre}}$ denotes the number of missed actual lane lines, and $\textit N_{\textit {gt}}$ indicates the number of all ground-truth lane lines.
\begin{equation}
\label{TP}
\textit{TP} = \frac{\textit {$\textit T_{\textit {Pre}}$}}{\textit {$\textit N_{\textit {gt}}$}}
\end{equation}
where $\textit T_{\textit{Pre}}$ denotes the number of correct predictions of lane lines, and $\textit N_{\textit {gt}}$ represents the number of all ground-truth lane lines.
These metrics are selected based on the criteria used in \cite{neven2018towards}, and \cite{lu2021super} to create a fair evaluation platform.

\subsection{Results}
\subsubsection{Visual Evaluation}
In this section, we show and discuss the results of each step on various images for visual evaluation of the RoaDSaVe method.
Fig. 6 includes six scenes with various challenges from the TuSimple and Caltech datasets, on which the results of the proposed method are presented. The lane lines detected prior to stimulation by the validity effectiveness module are depicted in blue, while the lines detected subsequent to stimulation by this module are represented in green.
In the following, the lane line positions in each image are numbered from left to right.

\begin{figure*}[!b]
\centering
\includegraphics[width=7in]{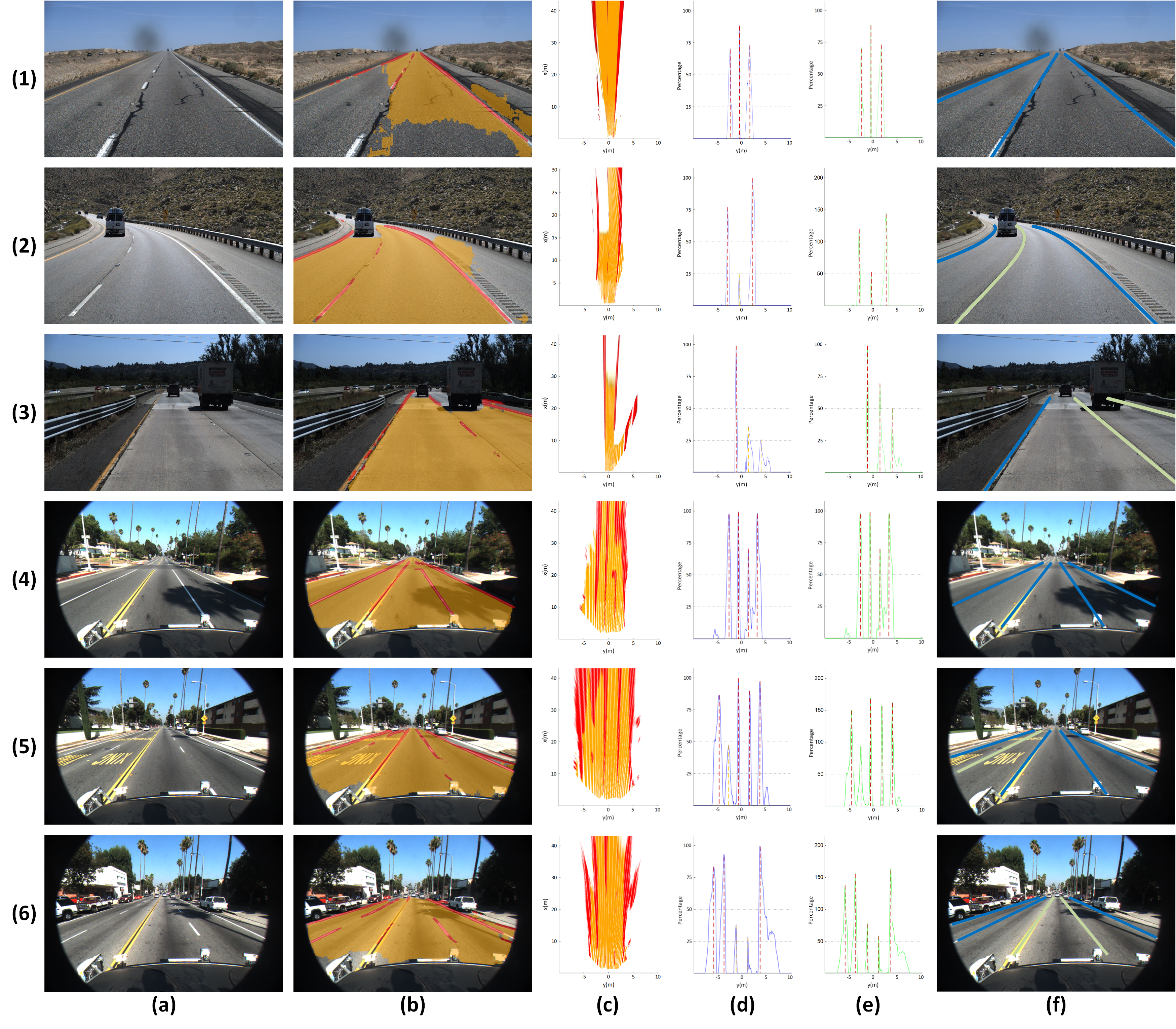}
\caption{Example results of the RoaDSaVe method on various scenes: (a) Original image, (b) Scene Awareness result, (c) Lateral Offset Graph, (d) Histogram of LOG (Before Validity Effectiveness module), (e) Histogram of LOG (After Validity Effectiveness module), (f) Final output.}
\label{fig_6}
\end{figure*}

The first row of Fig. 6 depicts a scene incorporating complex road texture, road cracks, and road curb challenges.
Despite the extant challenges, all the lines in this scene were detected before applying the validity effectiveness module.
In the second row, we face the challenges of occlusion and crack on a curved road, where detecting the middle line is possible with stimulation by other lines.
In the HOG diagram, the middle line has obtained only 26\% of the maximum length of the detected road, which increases to over 50\% by stimulating the last module.
The third row shows a scene that includes the challenges of poor road texture, worn and complex lines, and occlusion. 
According to the lateral offset graph, only line position one obtains the validity of the $\textit T_{\textit{VL}}$ threshold, and positions two and three are potential lines that have obtained only sufficient validity for the $\textit T_{\textit{PL}}$ threshold before stimulation.
In the scene of the fourth row, despite the shadow challenge, all lines have obtained sufficient validity for the $\textit T_{\textit{VL}}$ threshold using the semantic segmentation data of the robust scene awareness module.
In the 5th row, the presence of road markers between the lanes makes it challenging to identify line position two. The last module of our algorithm provides the necessary validity to identify the line in this area.
In the scene of the last row, we have long shadows, making it challenging to recognize position four as a line at first. 
Also, the complex road texture and the worn line make detection in position three difficult.
However, in the final output of the algorithm, these lines simply meet the $\textit T_{\textit{VL}}$ threshold.

Fig. 7 shows the visual results produced by three combinations of different modules: 1) The scene awareness module and the Super's physical inference, 2) The scene awareness module and our physical inference module (Basic method), and 3) The RoaDSaVe method. 
Our cost function can improve accuracy to some extent.

\begin{figure*}[!t]
\centering
\includegraphics[width=7in]{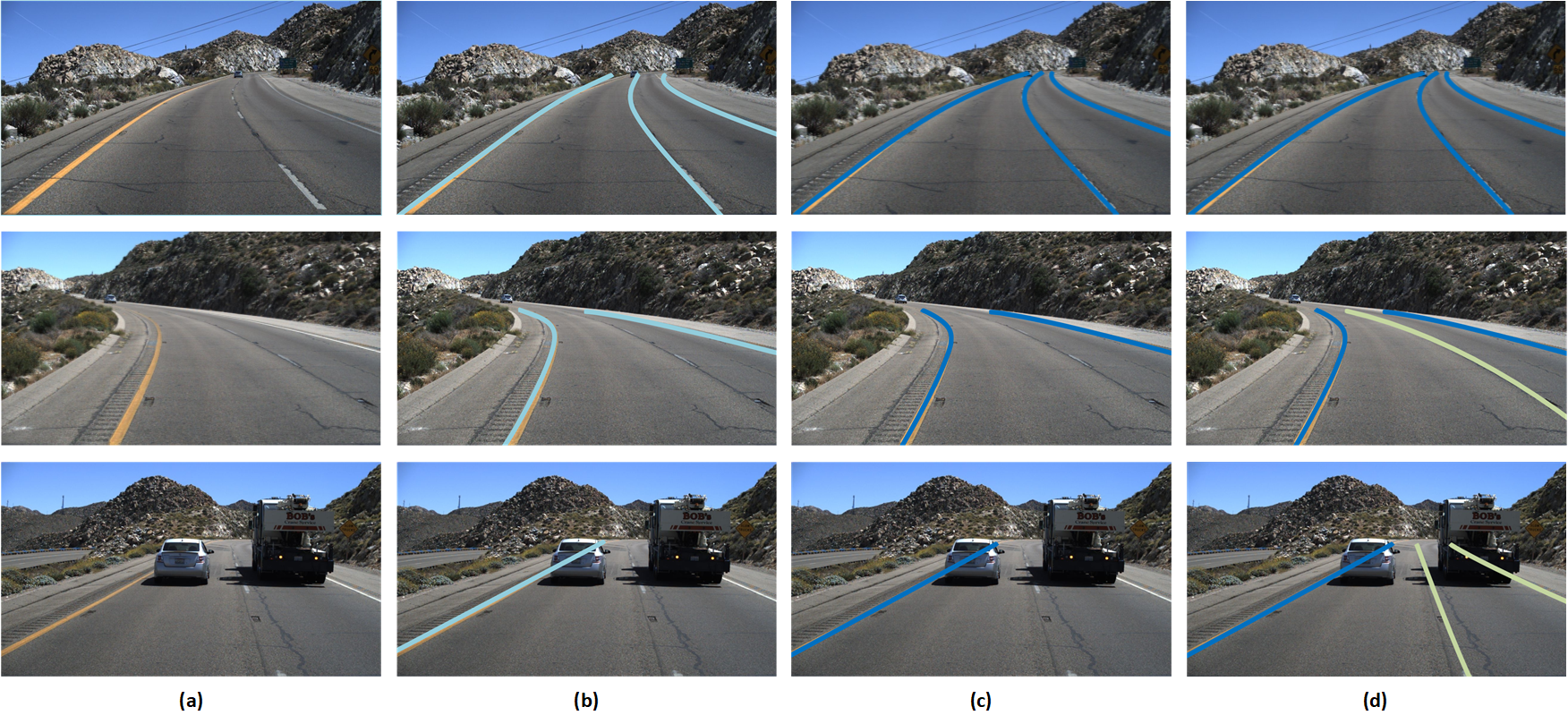}
\caption{Detection results of different algorithms on various scenes: (a) Original images, (b) Scene Awareness \& Super's Physical Inference, (c) Scene Awareness \& Our Physical Inference (Basic method), (d) RoaDSaVe method.}
\label{fig_7}
\end{figure*}

\subsubsection{Quantitative Evaluation}
In this part, a comparison is made between the proposed method and the state-of-the-art methods to evaluate its effectiveness. 

First, in order to validate the scene awareness module, we compare it with the most popular multitask networks. Table I shows the drivable area and lane line segmentation results on the BDD validation dataset. 
MultiNet\cite{teichmann2018multinet} is well known for its ability to perform multitask learning. This network utilizes a shared encoder and three independent decoders to perform scene classification, object detection and driving area segmentation simultaneously.
DLT-Net\cite{qian2019dlt} uses a shared encoder similar to MultiNet, but creates context tensors between sub-task decoders to share determined information.
Although both MultiNet and DLT-Net achieve reasonable performance in the drivable area segmentation task on the dataset they miss lane line detection, which is one of the most critical tasks for perception.
Yolop\cite{wu2022yolop} and YolopV2\cite{han2022yolopv2} create an encoder for feature extraction, and three independent heads to process different tasks. YolopV2, compared to its previous version, uses a powerful backbone structure for extracting features.
HybridNets\cite{vu2022hybridnets} proposes an efficient network consisting of an encoder and two heads. In this method, the encoder network automatically customizes aspect ratios for each level in a weighted bidirectional feature network.
Table I shows that the proposed scene awareness block outperforms all other methods for drivable area segmentation. The IoU of our network reaches 93.7\%, which is 0.5\% higher than the highest value among other networks. For the lane line segmentation, HybridNets achieves the best performance with 31.6\%. 
The scene awareness module achieves acceptable performance with about 0.7\% less than the HybridNets method.
The scene awareness achieves a speed of 16 frames per second when running on our hardware, demonstrating that our network can operate in real time.
Due to variations in hardware configurations across different implementations, comparing the reported speeds of networks in papers does not provide a fair evaluation.
Therefore, we executed the networks that have publicly available code under the same condition as our network and reported their speeds on our hardware.                                  
The obtained values reveal that our proposed method ranks behind two extremely fast versions of Yolop, namely Yolop and YolopV2.

\renewcommand{\footnotesize}{\small}
\begin{table}
\centering
\fontsize{10}{12}\selectfont
\caption{Perfomances of Multitask Networks under BDD Dataset}
\begin{tabular}{c c c c c c c}
\firsthline
\multicolumn{6}{c}{Semantic Segmentation Results} \\
\cline{1-6}
\multirow{3}{*}{Network} & \multirow{2}{*}{Drivable Area}  & \multirow{2}{*}{Lane Line} &Speed\\
    &\multirow{2}{*}{IoU(\textit {\%})} &\multirow{2}{*}{IoU(\textit {\%})} &\:(\textit{fps})\\
    &&&\textit{rs}$^{\textbf{1}}$\:\:\: \textit{ss}$^{\textbf{2}}$\\
\hline
MultiNet\cite{teichmann2018multinet} & 71.6 & NA &8.6 \:\: 5.2\\
DLT-Net\cite{qian2019dlt}      & 72.1    & NA   & 9.3 \:\:\: ---\\
Yolop\cite{wu2022yolop}       & 91.5     & 26.2    &  49  \:\:\:\:  20\\
YolopV2\cite{han2022yolopv2}       & 93.2     & 27.25 &   91\:\: \textbf{36.3}\\
HybridNets\cite{vu2022hybridnets}   & 90.5     & \textbf{31.6} &   28\:\: 12.2 \\
Scene Awareness& \textbf{93.7} & 30.88 &  16 \:\:\: 16\:  \\
\hline
\multicolumn{6}{l}{{\multirow{2}{*}{\small{$^{\textbf{1}}$reported speed in papers.}}}\:\:\:{\multirow{2}{*}{\small{$^{\textbf{2}}$simulation speed on our hardware.}}}}\\
\end{tabular}
\label{table:3}
\end{table}

In the next step, we compare the RoaDSaVe method with the state-of-the-art methods, including LaneNet\cite{neven2018towards}, SCNN\cite{pan2018spatial}, SUPER\cite{lu2021super}, Aly\cite{aly2008real}, and Chen \cite{chen2021multi}.
Table II and Table III report the evaluation results of algorithms on the Tusimple and Caltech datasets. 
We evaluate our algorithm in the image view to provide a fair comparison between the methods reported and our algorithm.
We conducted our tests without and with the validity effectiveness module to demonstrate its impact.

As shown in Table II, the RoaDSaVe method outperforms all other methods with an accuracy of 96.64\% and a FP value equal to 0.0423.
Comparing the FP column, we find that the Validity Effectiveness module does not increase incorrect lane line predictions. Due to the detection of more correct lane lines, the value of FP has even decreased compared to not using this module.
By comparing the values of FN, we will notice the broad impact of the validity effectiveness module in increasing the correct diagnosis. The FN value is significantly reduced compared to the basic method, which shows the efficiency of the proposed module. 
It is noticeable that LaneNet and SCNN are trained and tested on the TuSimple dataset. But the suggested method and SUPER are trained on other heterogeneous datasets and tested on TuSimple.

The results reported in Table III show that the proposed method performs better than other methods in the Caltech dataset.
We obtained an accuracy of 96.83\% and a TP of 0.988, which significantly improved compared to other methods and our baseline method.
As our method uses a high threshold for the valid line, the Super algorithm obtained a higher TP value than our basic method in this dataset. However, the accuracy value of the Super algorithm is not reported for comparison.

The average computing time for the physical inference module is 43 $\textit {ms}$, and for the validity effectiveness module is 11 $\textit {ms}$. 
Despite the use of weak hardware, the computing rate of the RoaDSaVe method is around 9 Hz, which indicates the ability to implement it in real-time.

\begin{table}
\centering
\fontsize{10}{12}\selectfont
\caption{Evaluation of Different Algorithms on the TuSimple Test Dataset}
\begin{tabular}{c c c c c c}
\firsthline
\multicolumn{4}{c}{Lane Detection Results} \\
\cline{1-4}
Algorithm & Accuracy (\textit {\%}) & FP  & FN \\
\hline
LaneNet\cite{neven2018towards}   &96.4     & 0.0780   & 0.0244 \\
SCNN\cite{pan2018spatial}       & 96.53     & 0.0617 & \textbf{0.0180}  \\
SUPER\cite{lu2021super}   & 95.9     &  NA & NA    \\
Basic method   & 96.18 & 0.0426 &  0.0292    \\
RoaDSaVe   & \textbf{96.64} & \textbf{0.0423} &  0.0208    \\
\lasthline
\end{tabular}
\label{table:4}
\end{table}

\begin{table}
\centering
\fontsize{10}{12}\selectfont
\caption{Evaluation of Different Algorithms on the Caltech Dataset}
\begin{tabular}{c c c c c c}
\firsthline
\multicolumn{3}{c}{\:\:\:\:\:\:\:\:\:\:\:\: Lane Detection Results (All Lanes) \:\:\:\:\:\:\:\:\:\:\:\:} \\
\cline{1-3}
Algorithm & Accuracy (\textit {\%}) & TP\\
\hline
Aly\cite{aly2008real}       & 90.89   &   0.869   \\
Chen et al.\cite{chen2021multi}       & 96.5   & NA    \\
SUPER\cite{lu2021super}   &NA   &  0.986     \\
Basic method   & 96.16 & 0.978       \\
RoaDSaVe   & \textbf{96.83} & \textbf{0.988}       \\
\lasthline
\end{tabular}
\label{table:5}
\end{table}

\subsection{Limitations and Future Works}
Although our method demonstrates an excellent performance on the test datasets and is highly effective for scenarios involving local challenges, it is important to acknowledge that the method has some limitations in certain situations.
Fig. 8 presents cases where our method did not successfully detect lane lines on the test datasets. 
One possible scenario that may lead to such failure is when the entire visible length of a line on the road is significantly challenged, and its position does not satisfy the required validity $\textit T_{\textit{PL}}$ threshold.
In such cases, the line is not considered a potential point and is not stimulated by valid points, ultimately resulting in the system's inability to detect it, as depicted in Fig. 8-1.
Another scenario occurs when the entire road scene is challenged; meanwhile, drivable area pixels are detected significantly more than lane line pixels, such that none of the line positions meet the required validity $\textit T_{\textit{VL}}$ threshold.
In such instances, none of the line positions are considered valid lines, and as a result, none of the potential lines are stimulated. Consequently, the system cannot recognize the scene lane lines, as illustrated in Fig. 8-2.

As an evident, the cases where our method encounters failures typically occur when challenges extend beyond a specific region and affect the scene on a global scale. 
To enhance the robustness of RoaDSaVe against such challenges, we plan to incorporate adversarial learning methods in the scene awareness module in the future.

\begin{figure}[!t]
\centerline{\includegraphics[width=\columnwidth]{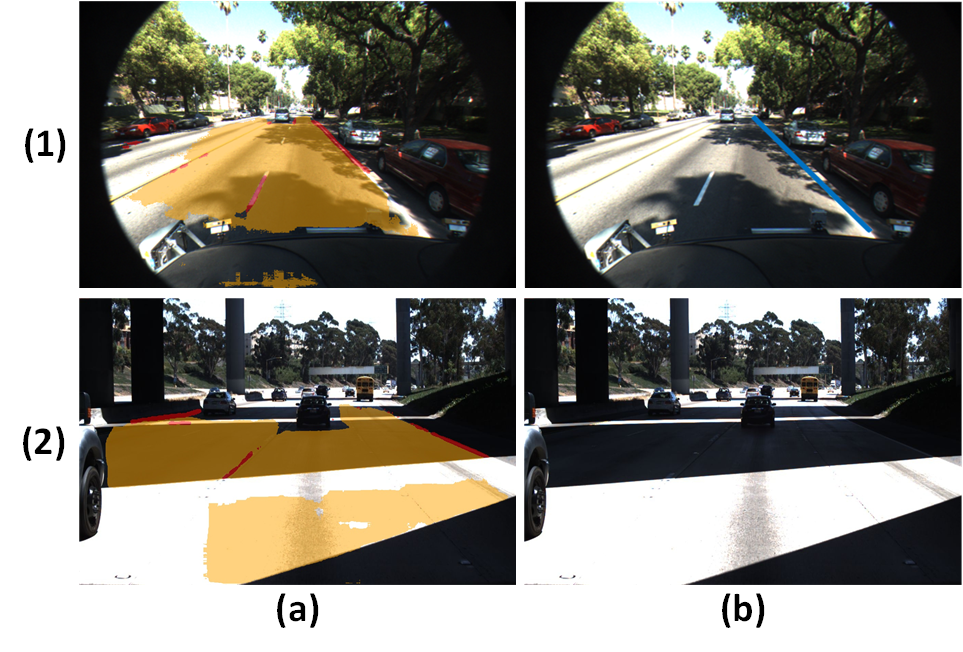}}
\caption{Examples of fail cases of the RoaDSaVe method: (a) Scene Awareness result, (b) Final output.}
\label{fig8}
\end{figure}

\section{Conclusion}
In this paper, we have proposed a novel lane detection method to handle scene challenges that occur locally. First, we designed a new neural network that has high accuracy in separating road and lane pixels by effectively combining spatial features and semantic features. In the next step, using an improved optimization method, we obtained the physical parameters of the lane lines based on the scene labels. Then, each lane line earns validity based on matching its parameters with other lines and the overall structure of the road. Finally, valid lines stimulate potential points for robust lane detection. 
These points are places that have line potential based on the road structure and valid lines, but their visual clues have not gained enough validity to be considered lines. 
Our qualitative and quantitative experiments demonstrate that our proposed method outperforms advanced methods and provides better performance in dealing with local challenges.
Overall, the RoaDSaVe method has significant potential to enhance lane detection in real-world scenarios.

%
%
\section*{Acknowledgment}

The authors would like to thank the researchers and technicians from the CST-Lab (Circuits and Systems and Test Laboratory, School of ECE, University of Tehran) for their valuable contributions, including equipment, insights, comments, discussions, and experiences, which greatly assisted this paper.

\bibliographystyle{IEEEtran}
\bibliography{Reference}

\begin{IEEEbiography}[{\includegraphics[width=1in,height=1.25in,clip,keepaspectratio]{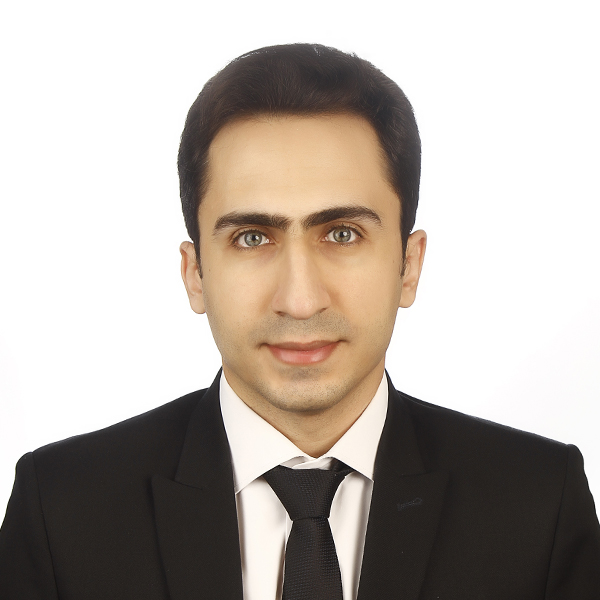}}]{Hossein Maghsoumi} was born in Tehran, Iran, in 1988. He received a B.Sc. degree in electrical engineering from Islamic Azad University - Saveh Branch, Markazi, Iran, in 2011, and an M.Sc. degree from K. N. Toosi University of Technology, Tehran, Iran, in 2014. Currently, he is pursuing a Ph.D. degree at the School of Electrical and Computer Engineering, University of Tehran. Since 2019, he has been working with the Advanced Vehicle and Technology Research LAB, PMDPartner GmbH, Nuremberg, Germany. His current activities and research interests include Autonomous Driving, Lane Detection and Tracking Systems, and Machine Learning Systems.
\end{IEEEbiography}

\begin{IEEEbiography}[{\includegraphics[width=1in,height=1.25in,clip,keepaspectratio]{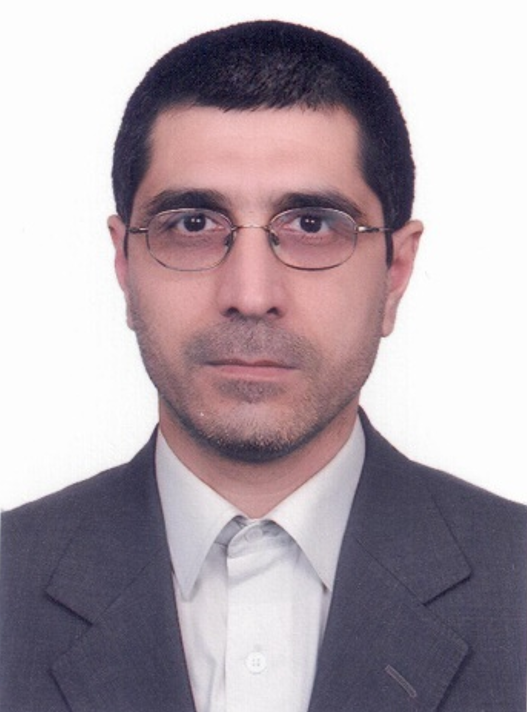}}]{Nasser Masoumi} received the B.Sc. and M.Sc. degrees in Electrical and Computer Engineering (ECE) from the University of Tehran (UT), Iran, in 1988 and 1990, respectively, and the Ph.D. degree in ECE from the University of Waterloo (UW), Waterloo, Canada, in 2001.
In 1991, he joined the School of ECE, UT, where he was the Head of the Department of Electronics for four years and then the Associate Chair for Research and Graduate Studies of the School of ECE for three years. He is currently a Professor with the School of ECE, departments of Electronics and Digital Systems, and an Adjunct Professor with the faculty of Entrepreneurship, UT.
He was the co-founder and the first President of the Science and Technology Park (STP) of UT, from 2005-2006. He was the Vice President for Research and Technology at the UT, from 2014-2015. He has been the founder and the director of Advanced VLSI, and RF Circuits and Systems and Test labs (CST-Lab), since 2003 and 2011, respectively. He is also very active and a professional consultant in Entrepreneurship, STP, incubators, accelerator centers, startup/spin-off companies, and Internationalization of Technology-Based Ventures.
His current activities and research interests include Smart Sensors (for Automotive, Smart Building, and Structural Health and Environmental Monitoring Systems), IoT Devices and Systems, WSN, Autonomous and Connected Cars, Heterogeneous Integration, Interconnects, Nanowires, EMI/EMC, WLCS Packaging, PCB, Nano/Bio-Technology, VLSI, Signal Integrity and Reliability, RF/Microwave circuits, spiral inductors, PAs, and CMOS high-performance and low-power design; Entrepreneurial Eco-System, Innovation, Productivity and Performance, Entrepreneurial technology development, NPD, and knowledge management.
Since 2019, Professor Masoumi has been with the CIARS (Center for Intelligent Antenna and Radio Systems), Department of ECE, at the University of Waterloo as a Visiting Professor. He has supervised several joint projects with CIARS and the Fatigue and Stress Analysis Lab Dept. of MME, UW. He is a member of several internationally recognized scientific and industrial organizations and referee committees for peer-reviewed journals. He has also served as a Scientific Committee
Member for many conferences and symposiums.
\end{IEEEbiography}

\begin{IEEEbiography}[{\includegraphics[width=1in,height=1.25in,clip,keepaspectratio]{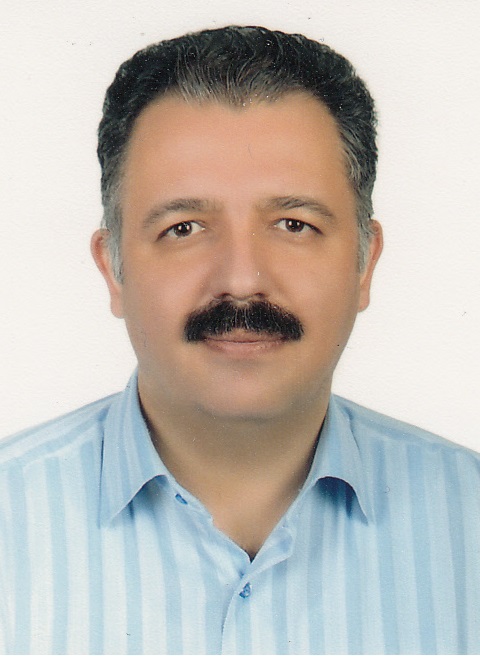}}]{Babak Nadjar Araabi} was born in Tehran, Iran, in 1969. He received the B.Sc. degree from the Sharif University of Technology in 1992, the M.Sc. degree from the University of Tehran, in 1996, and the Ph.D. degree from Texas A\&amp;M University, in 2001, all in electrical engineering.
In 2002, he joined the School of Electrical and Computer Engineering, University of Tehran, where he is currently a Professor
and the Founding Director of the Machine Learning and Computational Modeling Laboratory. From 2002 to 2016, he has been an Adjunct Faculty Member with the School of Cognitive Sciences, Institute for Research in Fundamental Sciences, Tehran. He has authored or coauthored over 150 scientific journal papers. His research interests lie primarily in machine learning and modeling. He is particularly interested in, pattern recognition, machine vision, deep learning, prediction and modeling in complex environments, neurofuzzy systems, and cognitive learning systems.
\end{IEEEbiography}

\end{document}